%% file: main.tex
\RequirePackage{fix-cm}
\documentclass{article}

\usepackage{microtype}
\usepackage{graphicx}
\usepackage{booktabs}
\usepackage{placeins}

  \usepackage[nohyperref,preprint]{icml2027}
  \makeatletter
  \renewcommand{\ICML@preprint}{\textit{Preprint.}}
  \makeatother

\usepackage{amsmath,amssymb,amsthm}

\usepackage{hyperref}
\usepackage{colortbl}
\definecolor{mydarkblue}{rgb}{0,0.08,0.45}
\definecolor{oursbg}{rgb}{0.918,0.969,0.965}
\newcommand{\cc}{\cellcolor{oursbg}}
  \hypersetup{
    pdftitle={CubeSA: Token-Level Sparse Attention for Multimodal Diffusion Transformers},
    pdfauthor={Kerry Yi},
    colorlinks=true,
    linkcolor=mydarkblue,
    citecolor=mydarkblue,
    filecolor=mydarkblue,
    urlcolor=mydarkblue
  }

\newtheorem{lemma}{Lemma}
\newtheorem{proposition}{Proposition}

\newcommand{\CubeSA}{\textsc{CubeSA}}
\icmltitlerunning{CubeSA: Token-Level Sparse Attention for Multimodal Diffusion Transformers}

\begin{document}
\raggedbottom
\lefthyphenmin=2
\righthyphenmin=3
\emergencystretch=2.0em

\twocolumn[
\icmltitle{CubeSA: Token-Level Sparse Attention for Multimodal Diffusion Transformers}

\begin{icmlauthorlist}
\icmlauthor{Kerry Yi}{ind}
\end{icmlauthorlist}

\icmlaffiliation{ind}{Independent Researcher}
\icmlcorrespondingauthor{Kerry Yi}{kerry.yi@outlook.com}
\icmlkeywords{Sparse Attention, Video Diffusion Transformers, Multimodal Generation}

\vskip 0.3in
]

\begin{NoHyper}
\printAffiliationsAndNotice{}
\end{NoHyper}

\begin{abstract}
Diffusion Transformers (DiTs) with full spatiotemporal attention achieve high-fidelity video and audiovisual generation, yet quadratic cost over long token sequences dominates inference latency. Because attention weights concentrate on a small fraction of critical tokens, sparse attention accelerates generation by skipping negligible query--key pairs. Existing video DiT methods primarily select coarse token blocks; because critical tokens are scattered across space and time, block selection wastes computation on irrelevant neighbors, misses isolated details, or requires costly online permutation. Conversely, selecting individual tokens independently per query yields low arithmetic intensity on GPUs because ungrouped queries cannot share key--value memory loads, and incurs high per-query scoring cost. We propose \CubeSA{}, a token-level sparse attention framework for pretrained DiTs. \CubeSA{} groups local spatiotemporal queries into cubes sharing a dynamically selected list of individual keys, amortizing key--value memory traffic and scoring across the cube while evaluating distinct weights per query. Keys are selected online by a low-rank indexer calibrated via layerwise self-distillation without backbone backpropagation. Across joint audiovisual generation, image- and reference-conditioned tasks, and few-step schedules, \CubeSA{} achieves $1.40$--$1.63\times$ measured DiT speedups and $+2.7$--$5.7$\,dB audiovisual PSNR over dynamic BF16 block sparsity, winning $119$ of $128$ held-out audiovisual clips ($+2.91$\,dB, 95\% CI $[2.50,3.31]$).
\end{abstract}

\begin{figure*}[t]
\centering
\includegraphics[width=\textwidth]{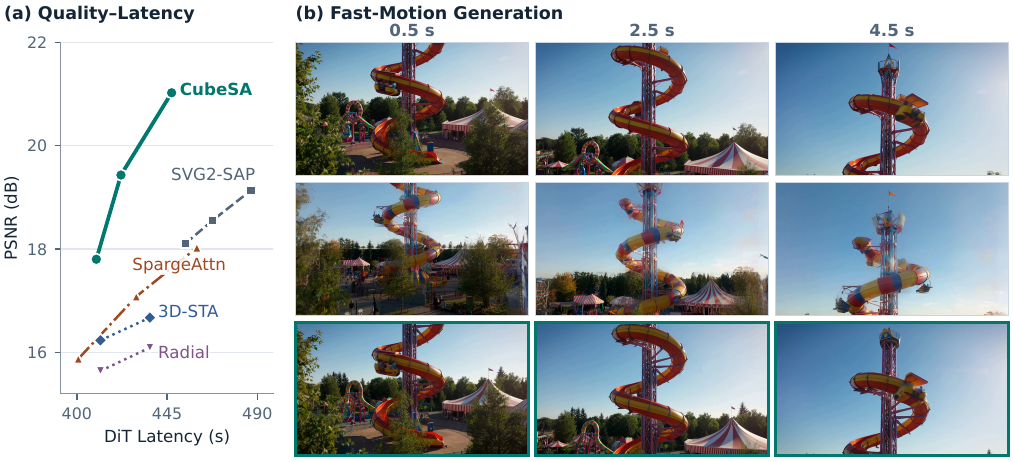}
\caption{MiniMax-H3 T2VA on VBench-32. (a) At High, \CubeSA{} beats BF16 SpargeAttn on all 32 clips ($+3.00$\,dB, paired 95\% CI $[2.31,3.74]$) while cutting measured DiT time from $459.8$ to $447.3$\,s ($409.7$\,s at Low). (b) Waterslide clip comparing Full Attention (top), SpargeAttn (middle), and \CubeSA{} (bottom, teal) at $0.5$, $2.5$, and $4.5$\,s ($+6.41$\,dB over SpargeAttn; median $+2.60$\,dB).}
\label{fig:teaser}
\end{figure*}

\section{Introduction}
\label{sec:intro}
Diffusion Transformers (DiTs)~\citep{peebles2023dit} lead high-resolution video and audiovisual generation~\citep{wan2025wan21,minimax2026h3}, attending across flattened spatiotemporal and multimodal tokens. As multi-second clips span tens of thousands of tokens per step, quadratic 3D attention dominates latency even with FlashAttention-3~\citep{shah2024flashattention3}.

Prior work exploits softmax sparsity by skipping low-weight pairs~\citep{zhang2025spargeattn,yang2025svg2}. Most video DiT methods operate at \emph{block granularity}, selecting contiguous tiles via local windows~\citep{zhang2025sta,li2025radial}, pooled or 3D-proxy gates and tail compensation~\citep{tan2025dsv,zhang2025spargeattn,li2026solattn}, distilled 3D-tile predictors~\citep{han2026veda}, or sparse tuning~\citep{zhang2025vsa}. Yet critical video tokens are scattered across space and time: when details or reflections span only a few patches in a tile, block selection wastes compute on irrelevant neighbors or drops isolated tokens, while online clustering and permutation~\citep{yang2025svg2} add per-step sorting and copy overhead.

Token-level key selection avoids block waste, yet naive per-query lists fail on multi-head DiTs (Table~\ref{tab:positioning}). First, tensor cores must reuse loaded KV vectors in SRAM across a query tile; unlike GQA LLMs where heads share loads~\citep{ainslie2023gqa,yuan2025nsa}, video DiTs use MHA, making per-query lists slower than dense attention (\S\ref{sec:roofline}). Second, per-query scoring is costly. Anchor and residual caches (Chipmunk~\citep{silveria2025chipmunk}, MC-Sparse~\citep{mcsparse2026}) add multi-layer state and anchor sensitivity, while mean-query Min-$P$ gather (VecAttention~\citep{liu2026vecattention}) washes out rotary phases and value norms; contemporaneous preprints refine raster blocks via Gaussian thresholds (Sol$^3$~\citep{fan2026sol3}), cluster queries with shared lists and residuals (ESTRA~\citep{liu2026estra}), or pair online SVD with union packing ($\phi>1$) and residuals (Token2Tile~\citep{wu2026token2tile}).

We design token sparsity around arithmetic intensity: hitting the GPU compute plateau requires sharing each loaded KV vector across a query group rather than blocking keys, as each $D$-D vector already forms coalesced SRAM reads without key permutation. Grouping adjacent 3D video queries into a cube sharing one token list scales intensity with cube size and amortizes scoring while keeping token precision and per-query weights.

We introduce \CubeSA{}, a token-level sparse attention framework for pretrained video and multimodal DiTs (Figure~\ref{fig:teaser}). \CubeSA{} packs video queries once per clip into 3D cubes while keeping conditioning and audio tokens in a dense prefix. On sparse steps, a low-rank indexer 3D-pools each cube and scores keys with a value-norm prior for Top-$p$ selection, calibrated layerwise via value-aware KL self-distillation without DiT backprop. We contribute: (i) an arithmetic-intensity and oracle-recall analysis of shared-list 3D query cubes; (ii) a self-distilled low-rank token indexer and SRAM gather kernel; and (iii) evaluations on MiniMax-H3 across text-to-audiovisual, image- and reference-conditioned, and few-step tasks.

\input{table1_positioning.tex}

\section{Preliminaries and Motivation}
\label{sec:motivation}
We first analyze token-sparse arithmetic intensity (\S\ref{sec:roofline}) and query--key locality (\S\ref{sec:asymmetry}) on multi-head DiTs.

\subsection{Token-Sparse Arithmetic Intensity in DiTs}
\label{sec:roofline}
\paragraph{Attention and hardware reuse.}
Each DiT head maps $S$ tokens to $Q, K, V \in \mathbb{R}^{S \times D}$ and computes $P = \mathrm{softmax}(Q K^\top / \sqrt{D})$ and $O = P V$~\citep{vaswani2017attention,peebles2023dit}. Tiled kernels stream $(Q, K, V)$ blocks through SRAM with online softmax~\citep{dao2024flashattention2,shah2024flashattention3}, while sparse attention restricts query $i$ to $I_i \subset \{0,\ldots,S-1\}$. Block-sparse DiTs~\citep{zhang2025sta,zhang2025spargeattn} reuse SRAM via $B_q \times B_k$ tiles~\citep{tang2024quest,gao2025seerattention}, whereas LLM token indexers (NSA~\citep{yuan2025nsa}, SeerAttention-R~\citep{gao2025seerattentionr}, DeepSeek-V3.2~\citep{deepseek2025v32}) share KV loads across $H_g > 1$ GQA heads~\citep{ainslie2023gqa}; video DiTs use MHA ($H_g = 1$), collapsing head sharing to one row (Table~\ref{tab:positioning}).

To quantify reuse across $B_q$ queries, let tile $T$ hold $M = H_g B_q$ query rows sharing one KV head, each selecting $K$ keys with union size $\phi(T) K$ ($1 \le \phi(T) \le M$).

\begin{lemma}[Useful work per byte]
\label{lem:ai}
Suppose each unique key and value is read from cold memory at $b$ bytes per element. Evaluating the full union bounds useful KV arithmetic intensity and useful matrix-op fraction by
\begin{equation}
\mathrm{AI}_{\mathrm{KV}}(T)\leq\frac{2M}{b\phi(T)},\quad
\eta_{\mathrm{useful}}(T)\leq\frac{1}{\phi(T)}.
\label{eq:ai_bound}
\end{equation}
The second bound is tight without padding.
\end{lemma}

At 16-bit precision ($b=2$), per-query lists ($\phi(T)=M$) cap $\mathrm{AI}_{\mathrm{KV}}$ at $1$ FLOP/B---below tensor-core ridge points---or waste $1 - 1/\phi(T)$ of ops over a padded union. Sharing one list across $M$ queries ($\phi(T)=1$) scales ideal KV intensity to $2M/b$ ($M$ FLOPs/B at $b=2$) with $\eta_{\mathrm{useful}}=1$; since each $D$-D KV vector forms coalesced cache-line reads, tokens stream into SRAM without key blocking.

\begin{figure*}[t]
\centering
\includegraphics[width=\textwidth]{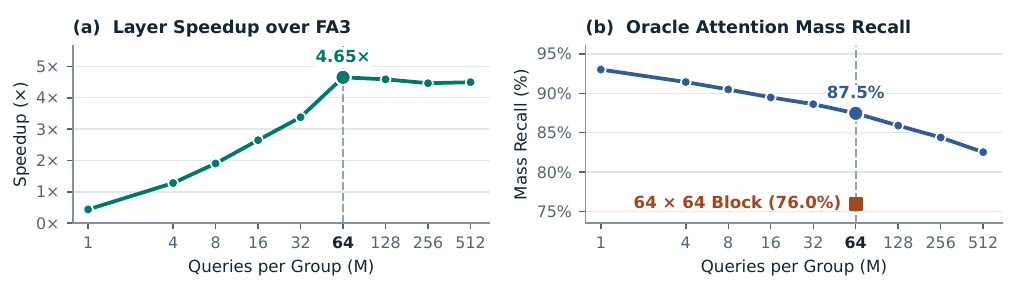}
\caption{Query grouping on H3 at 90\% sparsity: (a) CUDA-event layer speedup over FA3 across $M$; (b) shared-oracle mass recall on 4,096 interior queries ($87.5\%$ at $M=64$ vs.\ $76.0\%$ for a $64\times 64$ block oracle).}
\label{fig:knee}
\end{figure*}

\subsection{Asymmetric Query--Key Locality and Scoring Cost}
\label{sec:asymmetry}
\begin{figure*}[t]
\centering
\includegraphics[width=\textwidth]{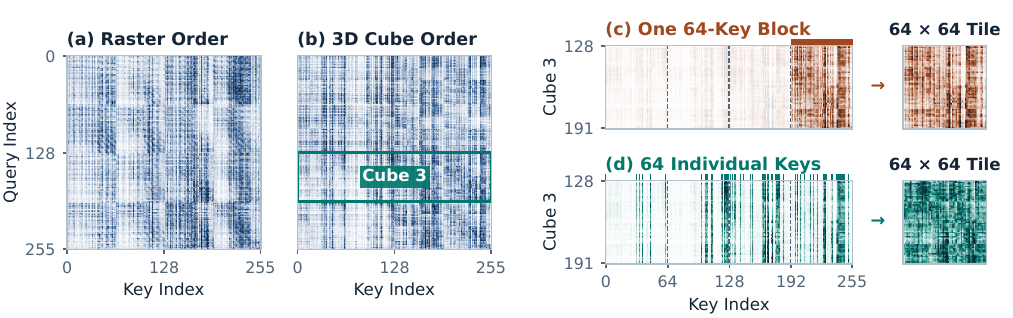}
\caption{H3 layer 22, head 21. Reordering from raster (a) to 3D cubes (b) aligns queries along rows while keys stay scattered: on rows 128--191, one aligned 64-key block (c) retains $36.0\%$ of crop mass vs.\ $78.0\%$ for 64 individual keys (d).}
\label{fig:anatomy}
\end{figure*}

\paragraph{3D query locality versus scattered critical keys.}
Sharing one support across $M$ queries preserves fidelity only when grouped queries attend to overlapping keys. Raster order separates adjacent patches, whereas 3D cubes group correlated queries (Figure~\ref{fig:anatomy}a,b). Sweeping $M$ on H3 (Figure~\ref{fig:knee}, Table~\ref{tab:ablations}a) shows a sharp knee: direct shared-list execution overtakes union kernels and hits the compute plateau at $M=64$, keeping $87.5\%$ of dense mass vs.\ $76.0\%$ for a $64\times 64$ block oracle.

On the key side, critical tokens remain dispersed even in 3D cube order (Figure~\ref{fig:anatomy}c,d): aligned key blocks waste budget on neighbors, while online key clustering~\citep{yang2025svg2} adds sort and copy overhead. A translation model formalizes 3D query shape and scoring of $N_V$ keys at sparsity $s \in [0,1)$.

\begin{proposition}[Optimal query box and scoring ratio]
\label{prop:box}
\textbf{(i) Box geometry.} Let a query group form a 3D box of sides $(a_1,a_2,a_3)$ and volume $\prod_{k=1}^3 a_k = M$, with each query attending to a translated box of integer sides $m_k\geq2$. The relaxed union volume $\prod_{k=1}^3(a_k+m_k-1)$ is uniquely minimized when $a_k/(m_k-1)$ is constant ($a_k=M^{1/3}$ when isotropic).
\textbf{(ii) Amortized token-scoring ratio.} Scoring $N_V$ keys against one $d_{\mathrm{idx}}$-D descriptor per $M$-query group has FLOP ratio to sparse video attention
\begin{equation}
\frac{2(N_V/M)N_V d_{\mathrm{idx}}}{4N_V^2(1-s)D}
=\frac{d_{\mathrm{idx}}}{2MD(1-s)}.
\label{eq:flop_ratio}
\end{equation}
\end{proposition}

Amortizing $d_{\mathrm{idx}} \le D$ over $M$ queries cuts scoring to $\mathcal{O}(1/M)$.

\section{CubeSA}
\label{sec:method}
\begin{figure*}[t]
\centering
\includegraphics[width=\textwidth]{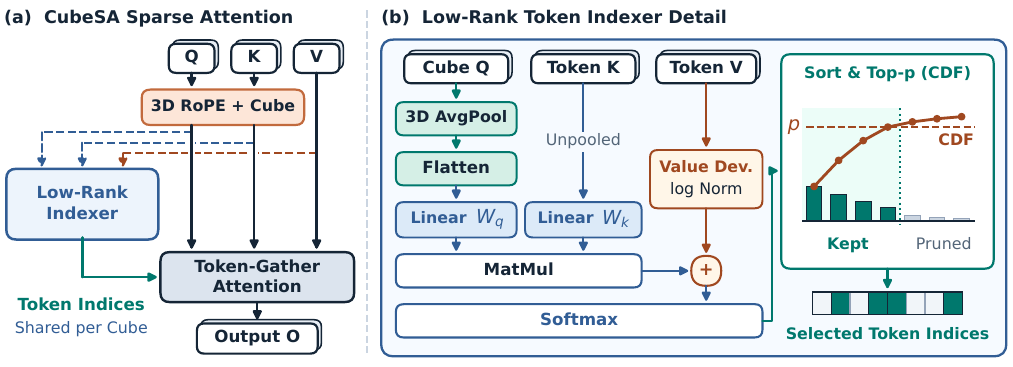}
\caption{One \CubeSA{} layer. (a) Video queries pack into 3D cubes sharing one token list while unpermuted KV vectors stream into SRAM. (b) The indexer 3D-pools and flattens each cube, adds log value deviation, and selects the Top-$p$ prefix.}
\label{fig:arch}
\end{figure*}

\CubeSA{} accelerates DiT attention in three stages (Figure~\ref{fig:arch}): one-time 3D query-cube packing (\S\ref{sec:layout}), 3D-pooled low-rank key scoring via layerwise value-aware distillation (\S\ref{sec:indexer}, Figure~\ref{fig:distill}), and Top-$p$ SRAM token gather (\S\ref{sec:kernel}).

\subsection{Query Cube Packing and Structured Support}
\label{sec:layout}
Multimodal DiTs interleave non-visual tokens (text, images, audio) with 3D video tokens; pruning cross-modal links hurts alignment, whereas adjacent video queries share supports (\S\ref{sec:motivation}). Once per clip, permutation $\pi$ places non-visual and edge tokens into a dense prefix $\mathcal{P}=\{0,\ldots,N_A-1\}$ and packs $N_V = M G$ video tokens $\mathcal{V}=\{N_A,\ldots,S-1\}$ into $G$ cubes $\{\mathcal{G}_g\}_{g=1}^{G}$ of size $M = c_t c_h c_w$ ($N_A \ll S$), applying $\pi,\pi^{-1}$ at clip endpoints.

In each layer and head $h$, prefix queries ($i \in \mathcal{P}$) attend densely to all $S$ keys, while cube $g$ shares support $I_{g,h} = \mathcal{P} \cup \mathcal{L}_g \cup \mathcal{J}_{g,h}$ combining $\mathcal{P}$, local neighborhood $\mathcal{L}_g = \bigcup_{c \in \mathcal{N}(g)} \mathcal{G}_c$, and dynamic nonlocal keys $\mathcal{J}_{g,h} \subset \mathcal{V}\setminus\mathcal{L}_g$ with distinct weights ($M\times$ KV memory reuse, Lemma~\ref{lem:ai}):
\begin{equation}
O_{i,K} = \sum_{j \in I_{g,h}} \frac{\exp(Q_i K_j^\top / \sqrt{D})}{\sum_{\ell \in I_{g,h}} \exp(Q_i K_\ell^\top / \sqrt{D})}\,V_j.
\label{eq:sparse_attn}
\end{equation}

\subsection{Low-Rank Indexer and Layerwise Self-Distillation}
\label{sec:indexer}
\paragraph{3D-pooled bilinear scorer.}
To select $\mathcal{J}_{g,h}$ online at low cost, each layer attaches a low-rank indexer (Figure~\ref{fig:arch}b). Because one cube mean washes out rotary-encoded edges while scoring all $M$ queries scales FLOPs by $M$, we apply stride-$(r_t,r_h,r_w)$ 3D average pooling within each $c_t\times c_h\times c_w$ cube and flatten the $B = \prod_{k\in\{t,h,w\}}(c_k/r_k)$ pooled vectors into $x_g = \operatorname{Flatten}(\operatorname{AvgPool3D}(\mathbf{Q}_{\mathcal{G}_g})) \in \mathbb{R}^{BD}$, keeping keys unpooled~\citep{tang2024quest,gao2025seerattention}. With retained mass $r_i = \sum_{j \in I_{g,h}} P_{i,j} \in (0,1]$ and $\bar{V} = \frac{1}{N_V}\sum_{j \in \mathcal{V}} V_j$, softmax renormalization yields $O_i - O_{i,K} = \frac{1}{r_i}\sum_{j \notin I_{g,h}} P_{i,j}(V_j - O_i)$~\citep{goel2025caote}, so $\|O_i - O_{i,K}\|_2 \le \frac{1}{r_i}\sum_{j \notin I_{g,h}} P_{i,j}\|V_j - \bar{V}\|_2 + \frac{1 - r_i}{r_i}\|O_i - \bar{V}\|_2$: centered value norms weight pruned keys while high empirical mass moderates $(1-r_i)/r_i$ (cube-shared Top-$p$ does not guarantee $r_i \ge p$). Candidate $j \in \mathcal{V}$ receives score:
\begin{equation}
\begin{aligned}
s_{g,j} &= (x_g W_q)(K_j W_k)^\top + K_j w_k + V_j w_v \\
&\quad + \alpha\log\max\{\|V_j - \hat{v}\|_2, \varepsilon\},
\end{aligned}
\label{eq:indexer}
\end{equation}
with rank-$d_{\mathrm{idx}}$ projections $W_q \in \mathbb{R}^{BD \times d_{\mathrm{idx}}}$ and $W_k \in \mathbb{R}^{D \times d_{\mathrm{idx}}}$ ($d_{\mathrm{idx}} \ll D$), priors $w_k, w_v \in \mathbb{R}^D$, $\alpha \in \mathbb{R}$, strided mean $\hat{v}$, and $\varepsilon > 0$ (key terms shared across $G$ cubes).

\begin{figure*}[t]
\centering
\includegraphics[width=\textwidth]{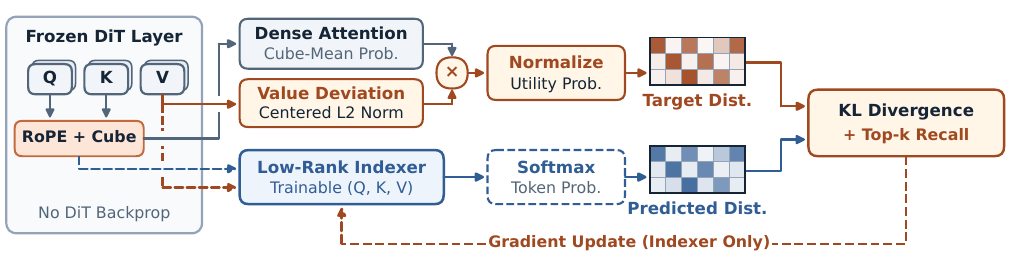}
\caption{Layerwise value-aware self-distillation on a frozen DiT. Each layer's indexer is calibrated in parallel: cube-mean dense probabilities multiply centered value norms to form target $p^\star_g$, supervising predicted $q_g$ via KL divergence and soft Top-$k$ recall.}
\label{fig:distill}
\end{figure*}

\paragraph{Layerwise value-aware self-distillation.}
Keeping DiT weights frozen, we calibrate all layers' indexers in parallel from dense activations~\citep{gao2025seerattention,deepseek2025v32} (Figure~\ref{fig:distill}). For cube $g$ and nonlocal candidates $\mathcal{C}_g \subset \mathcal{V}$, let $\bar{P}_{g,j} = \frac{1}{M}\sum_{i \in \mathcal{G}_g} P_{i,j}$ and $a_{g,j} = \bar{P}_{g,j}\max\{\|V_j - \bar{V}\|_2, \varepsilon\}^\beta$ ($\beta \in (0,1]$). Avoiding $G \times N_V$ targets, we supervise a stratified set $\mathcal{S} \subset \mathcal{V}$ of top ($\omega_j = 1$) and sampled tail ($\omega_j > 1$) keys on $j \in \mathcal{S}\cap\mathcal{C}_g$:
\begin{equation}
p^\star_{g,j} = \frac{\omega_j a_{g,j}}{\sum_{\ell \in \mathcal{S}\cap\mathcal{C}_g} \omega_\ell a_{g,\ell}}, \;
q_{g,j} = \frac{\omega_j \exp(s_{g,j})}{\sum_{\ell \in \mathcal{S}\cap\mathcal{C}_g} \omega_\ell \exp(s_{g,\ell})}.
\label{eq:distill_dist}
\end{equation}
$\mathrm{KL}(p^\star_g \| q_g)$ calibrates mass for Top-$p$ selection; standardizing unweighted logits on $\mathcal{S}\cap\mathcal{C}_g$ to $z_{g,j}$ with stop-gradient $k$-th order statistic $t_{g,k}$ and gate $u_{g,j} = \sigma((z_{g,j} - t_{g,k})/\tau_g)$ sharpens Top-$k$ boundaries:
\begin{equation}
\begin{aligned}
\mathcal{L}_g &= (1-\lambda_{\mathrm{rec}})\,\mathrm{KL}(p^\star_g \| q_g) + \lambda_{\mathrm{rec}}\,\mathcal{R}_g, \\
\mathcal{R}_g &= -\log\!\Bigl(\sum_j p^\star_{g,j} u_{g,j}\Bigr)
+ \mu\max\!\Bigl(0,\frac{\sum_j u_{g,j}}{k} - \kappa\Bigr),
\end{aligned}
\label{eq:klloss}
\end{equation}
cycled over budgets $k$ for arbitrary inference sparsity.

\subsection{Online \texorpdfstring{Top-$p$}{Top-p} Selection and Token-Gather Attention}
\label{sec:kernel}
After $w$ dense warmup steps, one threshold $p \in (0,1)$ controls sparsity across all layers and remaining steps (Algorithm~\ref{alg:cubesa}). Avoiding full $H \times G \times N_V$ score tensors, nonlocal scores run in reusable $8 \times G \times N_V$ BF16 head chunks while a two-level histogram over stride-16 sampled scores estimates each cutoff $\tau_{g,h}$ at mass $p$, compacting $\le C$ indices. Thread blocks load $\mathbf{Q}_{\mathcal{G}_g}$ on-chip and gather indexed $D$-D KV pairs into SRAM without packing or key permutation, computing per-query online softmax~\citep{dao2024flashattention2} in Eq.~\eqref{eq:sparse_attn}.

\begin{algorithm}[t]
\caption{Sparse layer execution in \CubeSA{}}
\label{alg:cubesa}
\small
\begin{algorithmic}[1]
\REQUIRE Permuted $Q,K,V$, sets $\mathcal{P},\{\mathcal{L}_g\}$, weights, $p,C$.
\STATE Apply RoPE to $Q,K$, pool $x_g$, and compute dense prefix $\mathcal{P}$.
\STATE Score Eq.~\eqref{eq:indexer}, estimate $\tau_{g,h}$, and compact $\le C$ keys.
\STATE Gather $(K_j,V_j)$ into SRAM for Eq.~\eqref{eq:sparse_attn} and return $O_{\cdot,K}$.
\end{algorithmic}
\end{algorithm}

\begin{figure*}[t]
\centering
\includegraphics[width=\textwidth]{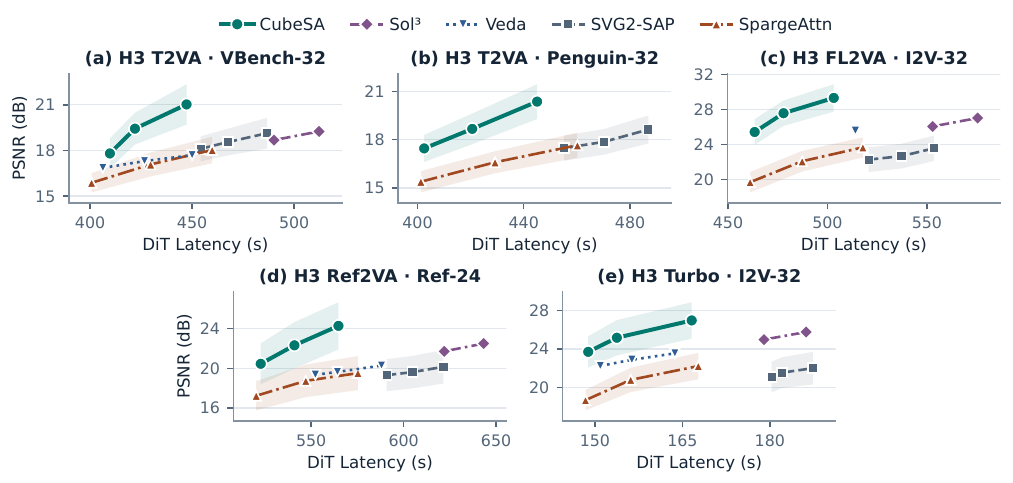}
\caption{Directly measured per-clip DiT denoising latency (s) and PSNR vs.\ dense BF16 generation across five MiniMax-H3 benchmarks for dynamic content-adaptive BF16 methods (95\% intervals shaded; static masks in Table~\ref{tab:main_multistep}).}
\label{fig:pareto}
\end{figure*}
\input{table2_multistep.tex}
\input{table3_fewstep_mem.tex}

\section{Experiments}
\label{sec:exp}
\subsection{Experimental Setup}
\label{sec:setup}
\paragraph{Model and benchmarks.}
We evaluate \CubeSA{} on a 96\,GiB NVIDIA H20 GPU using MiniMax-H3~\citep{minimax2026h3} (50 layers, 56 heads, $D=128$, 121-frame $1344\times768$ video jointly generated with 32\,kHz stereo audio). A single T2VA-calibrated indexer is evaluated on 25-step T2VA across three suites (VBench-32, VBench-160, and Penguin-32) and transferred zero-shot without recalibration to 25-step image-conditioned FL2VA (I2V-32), 25-step reference-conditioned Ref2VA-24, and eight-step distilled FL2VA-Turbo (I2V-32 and Confirm-10).

\paragraph{Metrics and baselines.}
Against dense FlashAttention-3 (FA3)~\citep{shah2024flashattention3} at matched seeds, we report PSNR, SSIM~\citep{wang2004ssim}, LPIPS~\citep{zhang2018lpips}, stereo 80-bin log-Mel L1, MUSIQ~\citep{ke2021musiq} (plus VBench~\citep{huang2024vbench} and HPSv2.1~\citep{wu2023hpsv2}), sparse-step video density (Keep\,\%, incl.\ local keys), and measured DiT wall-clock time ($T_{\mathrm{DiT}}$ in seconds, excl.\ prompt/image encoding and VAE decoding) with speedup over FA3 and paired 95\% bootstrap CIs; single-layer probes (Figure~\ref{fig:knee}, Table~\ref{tab:ablations}a,b) use CUDA events (ms/layer). Baselines span static 3D-STA and Radial~\citep{zhang2025sta,li2025radial}, block routers DSV, SpargeAttn, Sol-Attn, and official H3 Veda~\citep{tan2025dsv,zhang2025spargeattn,li2026solattn,han2026veda}, SVG2-SAP~\citep{yang2025svg2}, VecAttention (1D/3D), Sol$^3$, and FastCAOTE~\citep{liu2026vecattention,fan2026sol3,goel2025caote}, and anchor caches Chipmunk and MC-Sparse~\citep{silveria2025chipmunk,mcsparse2026}.

\paragraph{Implementation details.}
We set $M=64$ ($4\times4\times4$), $B=8$ (stride-2 3D average pool), $d_{\mathrm{idx}}=64$, and $|\mathcal{N}(g)|=1$ (self-cube local neighborhood), adding 207.2M parameters across all 50 layers ($0.60\%$ of the 34.5B backbone). Layerwise distillation on 144 disjoint T2VA clips ($|\mathcal{S}|=8{,}192$, $\beta=1$, $\lambda_{\mathrm{rec}}=0.35$) takes 6.54 GPU-hours in total (4.07 collection, 2.47 parallel fitting). Inference uses $w=3$ dense warmup steps for 25-step schedules ($w=1$ for eight-step Turbo) and $p \in \{0.8216, 0.90, 0.95\}$ for Low, Med, and High.

\subsection{Comparison with Online Sparse Attention}
\label{sec:main_results}
Across all MiniMax-H3 suites (Figure~\ref{fig:pareto}, Table~\ref{tab:main_multistep}), all 15 multi-point \CubeSA{} configurations lie on the empirical quality--latency frontier over both static and dynamic stateless BF16 baselines. On 25-step T2VA (VBench-32), \CubeSA{} High ($447.3$\,s, $1.49\times$, $21.03$\,dB) beats static 3D-STA and Radial by $4.36$--$4.94$\,dB and wins all 32 clips over SpargeAttn ($+3.00$\,dB, CI $[2.31,\allowbreak 3.75]$, $12.6$\,s faster), official H3 Veda ($+3.34$\,dB, CI $[2.71,\allowbreak 4.02]$; \CubeSA{} Low at $409.7$\,s already beats Veda High), and VecAttention ($+3.81$\,dB over 1D and $+3.04$\,dB over 3D, $11.7$\,s faster). High also beats DSV by $+3.00$\,dB (31/32), Sol-Attn by $+2.07$\,dB (31/32, $20.9$\,s faster), SVG2-SAP by $+1.89$\,dB ($39.5$\,s faster), and Sol$^3$ by $+1.77$\,dB (29/32, $64.9$\,s faster), matches dense FA3 on HPSv2.1 ($26.39$ vs.\ $26.32$; $25.29$ SpargeAttn) and VBench ($97.46/96.08$ vs.\ $97.03/96.16$), and wins 119/128 disjoint VBench-160 clips over SpargeAttn ($+2.91$\,dB, $[2.50,\allowbreak 3.31]$) and 30/32 Penguin-32 clips ($+2.71$\,dB). Transferred zero-shot, \CubeSA{} High beats SpargeAttn, Veda, VecAttention-3D, DSV, Sol-Attn, and Sol$^3$ by $+2.30$--$5.67$\,dB on FL2VA ($503.2$\,s), $+1.78$--$4.94$\,dB on Ref2VA ($564.8$\,s, winning 24/24 clips over native R2VA Veda at all three budgets), and $+1.21$--$4.75$\,dB on eight-step Turbo ($166.6$\,s), while reducing stereo Mel L1 error by up to 58\%.

\subsection{Comparison with Cross-Step Anchor Caching}
\label{sec:mc_comparison}
Table~\ref{tab:fewstep_memory} compares stateless \CubeSA{} with stateful MC-Sparse~\citep{mcsparse2026} and Chipmunk~\citep{silveria2025chipmunk}, which calibrate top keys on dense anchors and stream cached unselected residuals ($\Delta O = O_{\mathrm{dense}} - O_{\mathrm{sparse}}$) across reuse steps. On 25-step H3 (Table~\ref{tab:fewstep_memory}a), \CubeSA{} High beats step-0 MC $[0,8,16]$ on FL2VA by $+3.93$\,dB ($503.2$ vs.\ $587.9$\,s) and matches delayed-anchor MC $[2,10,18]$ ($+0.03$\,dB on T2VA; $-0.35$\,dB on FL2VA) while running $70.4$ and $107.0$\,s faster per clip; 50-layer CPU residual streaming slows Chipmunk $[3,13]$ to $628.0$--$685.5$\,s ($1.06\times$ FA3, $180.7$--$182.3$\,s slower than High). On eight-step Turbo (Table~\ref{tab:fewstep_memory}b), both stateful caches are sensitive to anchor placement: calibrating on step 0 without extra dense warmup (MC $[0]$, $186.0$\,s, $24.16$\,dB; Chipmunk $[0]$, $238.6$\,s, $24.29$\,dB) trails \CubeSA{} High ($166.6$\,s, $26.96$\,dB) by $2.67$--$2.80$\,dB ($+2.46$\,dB on Confirm-10) while requiring 50-layer residual storage. Running two dense steps out of eight ($w{=}1$, step-1 anchor) lifts MC $[1]$ ($202.1$\,s) and Chipmunk $[1]$ ($247.8$\,s, slower than FA3) to $29.45$--$29.46$\,dB at higher compute cost, whereas stateless \CubeSA{} Med and High save $17.6$--$37.9\%$ DiT wall-clock time ($153.8$ and $166.6$\,s).

\begin{figure*}[t]
\centering
\includegraphics[width=\textwidth]{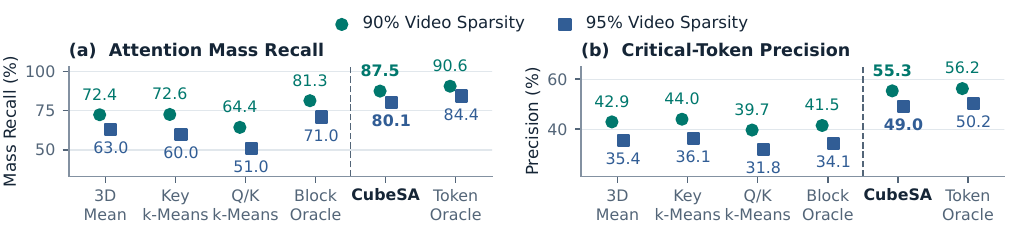}
\caption{Mass recall (a) and critical-token precision (b) at 90\% and 95\% sparsity ($S{=}39{,}009$): \CubeSA{} beats the $64{\times}64$ Block Oracle.}
\label{fig:diag3_ceiling}
\end{figure*}

\input{table4_ablations.tex}
\subsection{Ablation Study}
\label{sec:ablations}
\paragraph{3D query-cube volume and token gather vs.\ key blocking.}
Table~\ref{tab:ablations}a sweeps cube volume $M$ at 90\% sparsity: per-query selection ($M=1$) gets 93.0\% recall at $0.44\times$ FA3 from unshared KV loads (Lemma~\ref{lem:ai}), $M=16$ remains memory-bound ($2.65\times$), and $M=64$ ($4\times4\times4$) hits the compute plateau ($123.5$\,ms, $4.65\times$, 87.5\% recall vs.\ 76.0\% block oracle) before $M=512$ drops to 82.5\%; replacing 1D raster grouping in VecAttention with $4\times4\times4$ cubes likewise adds $+0.78$--$1.34$\,dB across all four H3 tasks at zero latency cost. At equal payload (Table~\ref{tab:ablations}b), $64\times1$ token gather matches a sorted $64\times64$ block kernel ($82.5$ vs.\ $82.8$\,ms) because each $D=128$ BF16 vector spans two 128B cache lines, while across a full layer at 90\% and 95\% sparsity (Figure~\ref{fig:diag3_ceiling}), $64\times1$ \CubeSA{} ($87.5\%$/$80.1\%$ recall, $55.3\%$/$49.0\%$ precision) surpasses block pooling ($72.4\%$/$63.0\%$), online Q/K clustering ($64.4\%$/$51.0\%$, $165.9$\,ms), and the $64\times64$ Block Oracle ($81.3\%$/$71.0\%$) toward the Token Oracle ($90.6\%$/$84.4\%$).

\paragraph{Indexer distillation, warmup, and structured support.}
Across all 50 layers on T2VA at ${\approx}23\%$ keep (Table~\ref{tab:ablations}c), training-free cube mean ($18.79$\,dB) and 3D-pool maximum ($19.18$\,dB) lag learned indexing. QK-only distillation ($\bar{P}_g$, no $V$) reaches $20.27$\,dB; supervising that QK student with value-weighted $p^\star_g$ adds $+0.30$\,dB (paired 95\% CI $[0.10,\allowbreak 0.49]$, $-9.2\%$ Mel, $20.57$\,dB), and full $B=8$ value-aware indexing reaches $20.71$\,dB ($+0.45$\,dB, $[0.16,\allowbreak 0.74]$ over QK-only). On eight-step Turbo (Table~\ref{tab:ablations}d), omitting dense warmup ($w=0$) loses $4.70$\,dB ($20.46$ vs.\ $25.16$\,dB) and omitting the local self-cube $\mathcal{L}_g$ costs $1.75$\,dB ($23.41$\,dB), while online Top-$p$ matches fixed Top-$K$ within CI ($25.16$ vs.\ $25.29$\,dB, Mel $0.420$ vs.\ $0.446$) and adapts automatically across sequence lengths.

\section{Related Work}
\label{sec:related}
\paragraph{Sparse attention and learned indexing in LLMs.}
Long-context LLMs accelerate causal attention via routing, block gates, and output-error eviction: MInference~\citep{jiang2024minference}, Quest~\citep{tang2024quest}, FlexPrefill~\citep{lai2025flexprefill}, XAttention~\citep{xu2025xattention}, and CAOTE~\citep{goel2025caote}. MoBA~\citep{lu2025moba}, NSA~\citep{yuan2025nsa}, and InfLLM-V2~\citep{zhao2025infllmv2} exploit GQA~\citep{ainslie2023gqa} ($H_g > 1$) for head-shared KV loads; SeerAttention(-R) distills gates~\citep{gao2025seerattention,gao2025seerattentionr} and DeepSeek-V3.2 trains a low-rank indexer~\citep{deepseek2025v32}. Video DiTs use MHA ($H_g = 1$); \CubeSA{} shares token lists across 3D cubes with centered value norms.

\paragraph{Sparse attention in diffusion transformers.}
Static tiles in STA and Radial~\citep{zhang2025sta,li2025radial} lack content adaptation, while VSA and SLA~\citep{zhang2025vsa,zhang2026sla} tune backbones. Block routers use window pooling (DiTFastAttn~\citep{yuan2024ditfastattn}), head routing (SVG~\citep{xi2025svg}), 3D-proxy or pooled gates (DSV~\citep{tan2025dsv}, SpargeAttn~\citep{zhang2025spargeattn}), block-mean tails (Sol-Attn~\citep{li2026solengine,li2026solattn}), distilled 3D-tile gates (Veda~\citep{han2026veda}), or permutation (SVG2~\citep{yang2025svg2}), while Chipmunk and MC-Sparse~\citep{silveria2025chipmunk,mcsparse2026} cache cross-step residuals. VecAttention~\citep{liu2026vecattention} gathers tokens via mean-query Min-$P$ gates; contemporaneous preprints refine raster blocks via Gaussian thresholds (Sol$^3$~\citep{fan2026sol3}), cluster queries with shared lists and residuals (ESTRA~\citep{liu2026estra}), or use online SVD, union packing ($\phi>1$), and residuals (Token2Tile~\citep{wu2026token2tile}; no code released at submission). \CubeSA{} pairs fixed 3D cubes ($\phi=1$), value-aware distillation, and SRAM gather (Table~\ref{tab:ablations}a--c), and is orthogonal to step caching~\citep{zhao2025pab,liu2025teacache} and low-bit kernels~\citep{zhang2024sageattention2}.

\section{Conclusion and Limitations}
\label{sec:conclusion}
We presented \CubeSA{}, an online token-level sparse attention framework for pretrained multimodal DiTs. Reusing KV vectors across 3D query cubes with a distilled 3D-pooled value-aware indexer and SRAM gather yields $1.40\times$ to $1.63\times$ measured DiT speedups and $+2.7$ to $+5.7$\,dB audiovisual PSNR over dynamic BF16 block sparsity across MiniMax-H3 benchmarks.

\paragraph{Limitations and future work.}
Layerwise distillation avoids DiT backprop (6.54 GPU-hours on H3) and transfers zero-shot across conditioned and distilled schedules, yet adapting to new backbones requires one-time calibration (${\sim}107$ High clips vs.\ FA3, ${\sim}596$ vs.\ SVG2-SAP) and $w \ge 1$ dense warmup steps. Because frozen linear projections and FFNs account for a large share of DiT time at moderate sequence lengths, combining token-sparse attention with FFN sparsity and human preference studies is promising future work.

\FloatBarrier

\section*{Impact Statement}
This paper studies sparse attention for accelerating pretrained multimodal video-and-audio diffusion transformers without retraining the backbone. Reducing inference compute and working-memory overhead can lower energy consumption and broaden research access to high-resolution audiovisual generative models. Because faster generation can also lower the cost of producing deceptive synthetic media, deployments of accelerated video-and-audio generators should incorporate provenance, watermarking, and content-safety safeguards established for foundation generative models.

\bibliography{references}
\bibliographystyle{icml2027}

\end{document}

%% file: table1_positioning.tex
\begin{table*}[t]
\centering
\caption{Sparse attention paradigms. MHA AI is ideal 16-bit ($b=2$) useful KV arithmetic intensity (FLOPs/B, $H_g=1$, Lemma~\ref{lem:ai}); $\phi \ge 1$ is key-union inflation and dashes mark cluster- or schedule-dependent tiles.}
\label{tab:positioning}
\fontsize{8.25}{9.85}\selectfont
\renewcommand{\arraystretch}{1.04}
\setlength{\tabcolsep}{4.45pt}
\begin{tabular}[t]{llllr}
\toprule
\textbf{Paradigm / Method} & \textbf{Query Group} & \textbf{Key Unit} & \textbf{Selection \& Execution Path} & \textbf{MHA AI} \\
\midrule
Per-query token & $1$ query & Token & Independent per-query top-$k$ & $1$ \\
Head-shared (NSA, DSA) & $H_g$ heads & Token / block & GQA/MQA head-shared indexer & $1$ \\
3D-STA / Radial & $M$-query tile & 3D tile & Static spatiotemporal mask & $M$ \\
SpargeAttn / Sol-Attn / DSV & $B_q$ block / cube & $B_k$ block & Pooled or 3D-proxy QK gate / block-mean tail & $B_q$ \\
Veda~\citep{han2026veda} & $M$-query 3D tile & 3D tile & KL-distilled low-rank QK 3D-tile predictor & $M$ \\
SVG2-SAP & Online cluster & Online cluster & Per-step $k$-means + memory permutation & --- \\
MC-Sparse / Chipmunk & PCA / 3D group & Token + $\Delta O$ & Anchor top-$K$ or col-summed $P$ + residual cache & --- \\
VecAttention~\citep{liu2026vecattention} & $B_q$ query block & Token & Mean-query Min-$P$ threshold + vector gather & $B_q$ \\
Sol$^3$~\citep{fan2026sol3} & $B_q$ raster tile & Block + token & Gaussian block-to-token routing + block-mean tail & $B_q$ \\
ESTRA~\citep{liu2026estra} & Online cluster & Token + centroid & Query clustering + shared token list + variance residual & --- \\
Token2Tile~\citep{wu2026token2tile} & Cluster union & Token union & Online SVD + union tile packing ($\phi>1$) + residual & $M/\phi$ \\
\rowcolor{oursbg}\textbf{CubeSA (Ours)} & \textbf{$M$-query 3D cube} & \textbf{Token} & \textbf{Value-distilled 3D-pool indexer + in-SRAM gather} & $\mathbf{M}$ \\
\bottomrule
\end{tabular}
\end{table*}

%% file: table2_multistep.tex
\begin{table*}[t]
\centering
\caption{Stateless BF16 sparse attention across 25-step and eight-step MiniMax-H3 audiovisual generation. Keep (\%) is sparse-step video density; DiT (s) is directly measured per-clip denoising latency and Speedup is vs.\ Dense FA3.}
\label{tab:main_multistep}
\fontsize{8.45}{10.0}\selectfont
\renewcommand{\arraystretch}{1.02}
\setlength{\tabcolsep}{8.6pt}
\begin{tabular}[t]{llrrrrrrr}
\toprule
\textbf{Benchmark} & \textbf{Method} & \textbf{Keep (\%)} & \textbf{DiT (s)} & \textbf{Speedup} & \textbf{PSNR} & \textbf{SSIM} & \textbf{LPIPS} & \textbf{Mel} \\
\midrule
\textbf{H3 T2VA} & Dense FA3 & 100.0 & 668.1 & 1.00$\times$ & --- & --- & --- & --- \\
\textit{VBench-32, 25s} & 3D-STA & 22.9 & 436.4 & 1.53$\times$ & 16.67 & 0.6237 & 0.4446 & 0.937 \\
 & VecAttention (3D) & 22.9 & 459.0 & 1.46$\times$ & 17.99 & 0.6637 & 0.4113 & 0.774 \\
 & Veda (official H3) & 18.1 & 450.0 & 1.48$\times$ & 17.69 & 0.6608 & 0.4126 & 0.771 \\
 & DSV (3D-proxy block) & 22.9 & 441.4 & 1.51$\times$ & 18.02 & 0.6626 & 0.4130 & 0.739 \\
 & SpargeAttn & 27.1 & 459.8 & 1.45$\times$ & 18.03 & 0.6611 & 0.4301 & 0.689 \\
 & Sol-Attn & 29.8 & 468.2 & 1.43$\times$ & 18.95 & 0.6818 & 0.3739 & 0.566 \\
 & SVG2-SAP & 13.7 & 486.8 & 1.37$\times$ & 19.14 & 0.6918 & 0.4053 & 0.711 \\
 & Sol$^3$ & 21.1 & 512.2 & 1.30$\times$ & 19.25 & 0.6948 & 0.3693 & 0.563 \\
 & \cc CubeSA Low & \cc 9.5 & \cc \textbf{409.7} & \cc \textbf{1.63$\times$} & \cc 17.80 & \cc 0.6586 & \cc 0.4117 & \cc 0.730 \\
 & \cc CubeSA Med & \cc 15.3 & \cc 422.0 & \cc 1.58$\times$ & \cc 19.43 & \cc 0.7053 & \cc 0.3607 & \cc 0.529 \\
 & \cc CubeSA High & \cc 22.8 & \cc 447.3 & \cc 1.49$\times$ & \cc \textbf{21.03} & \cc \textbf{0.7444} & \cc \textbf{0.3153} & \cc \textbf{0.415} \\
\midrule
\textbf{H3 FL2VA} & Dense FA3 & 100.0 & 727.2 & 1.00$\times$ & --- & --- & --- & --- \\
\textit{I2V-32, 25s} & SpargeAttn & 27.1 & 517.8 & 1.40$\times$ & 23.67 & 0.7722 & 0.2327 & 0.525 \\
\textit{(zero-shot)} & SVG2-SAP & 13.9 & 553.7 & 1.31$\times$ & 23.57 & 0.7393 & 0.2462 & 0.458 \\
 & Veda (official H3) & 18.1 & 514.0 & 1.41$\times$ & 25.57 & 0.8160 & 0.1768 & 0.445 \\
 & Sol$^3$ & 20.7 & 575.5 & 1.26$\times$ & 27.04 & 0.8521 & 0.1629 & 0.324 \\
 & \cc CubeSA Low & \cc 9.4 & \cc \textbf{463.4} & \cc \textbf{1.57$\times$} & \cc 25.43 & \cc 0.8188 & \cc 0.1799 & \cc 0.550 \\
 & \cc CubeSA Med & \cc 14.9 & \cc 477.9 & \cc 1.52$\times$ & \cc 27.59 & \cc 0.8688 & \cc 0.1484 & \cc 0.369 \\
 & \cc CubeSA High & \cc 22.4 & \cc 503.2 & \cc 1.45$\times$ & \cc \textbf{29.34} & \cc \textbf{0.8943} & \cc \textbf{0.1315} & \cc \textbf{0.311} \\
\midrule
\textbf{H3 Ref2VA} & Dense FA3 & 100.0 & 789.1 & 1.00$\times$ & --- & --- & --- & --- \\
\textit{Ref2VA-24, 25s} & SpargeAttn & 23.6 & 575.3 & 1.37$\times$ & 19.51 & 0.7302 & 0.3953 & 0.760 \\
\textit{(zero-shot)} & SVG2-SAP & 12.6 & 621.6 & 1.27$\times$ & 20.15 & 0.7488 & 0.3797 & 0.896 \\
 & Veda (native R2VA) & 18.1 & 588.0 & 1.34$\times$ & 20.27 & 0.7444 & 0.3543 & 0.733 \\
 & Sol$^3$ & 21.3 & 643.3 & 1.23$\times$ & 22.50 & 0.8053 & 0.2916 & \textbf{0.568} \\
 & \cc CubeSA Low & \cc 8.7 & \cc \textbf{522.7} & \cc \textbf{1.51$\times$} & \cc 20.45 & \cc 0.7533 & \cc 0.3435 & \cc 0.809 \\
 & \cc CubeSA Med & \cc 13.9 & \cc 541.0 & \cc 1.46$\times$ & \cc 22.32 & \cc 0.7916 & \cc 0.3001 & \cc 0.684 \\
 & \cc CubeSA High & \cc 21.0 & \cc 564.8 & \cc 1.40$\times$ & \cc \textbf{24.28} & \cc \textbf{0.8361} & \cc \textbf{0.2552} & \cc 0.596 \\
\midrule
\textbf{H3 Turbo} & Dense FA3 & 100.0 & 235.7 & 1.00$\times$ & --- & --- & --- & --- \\
\textit{I2V-32, 8s} & SpargeAttn & 26.4 & 167.7 & 1.40$\times$ & 22.22 & 0.7109 & 0.2738 & 0.542 \\
\textit{(zero-shot)} & SVG2-SAP & 13.9 & 187.4 & 1.26$\times$ & 22.00 & 0.6839 & 0.2899 & 0.556 \\
 & Veda (official H3) & 17.3 & 163.7 & 1.44$\times$ & 23.54 & 0.7374 & 0.2373 & 0.559 \\
 & Sol$^3$ & 20.8 & 186.2 & 1.27$\times$ & 25.76 & 0.8124 & 0.1923 & 0.479 \\
 & \cc CubeSA Low & \cc 9.2 & \cc \textbf{148.9} & \cc \textbf{1.58$\times$} & \cc 23.70 & \cc 0.7532 & \cc 0.2221 & \cc 0.549 \\
 & \cc CubeSA Med & \cc 14.5 & \cc 153.8 & \cc 1.53$\times$ & \cc 25.16 & \cc 0.7944 & \cc 0.1979 & \cc 0.420 \\
 & \cc CubeSA High & \cc 21.9 & \cc 166.6 & \cc 1.41$\times$ & \cc \textbf{26.96} & \cc \textbf{0.8346} & \cc \textbf{0.1761} & \cc \textbf{0.363} \\
\bottomrule
\end{tabular}
\end{table*}

%% file: table3_fewstep_mem.tex
\begin{table*}[t]
\centering
\caption{Stateless \CubeSA{} vs.\ cross-step anchor and residual caching (MC-Sparse, Chipmunk) on (a) 25-step MiniMax-H3 and (b) eight-step H3 FL2VA-Turbo generation. Brackets list calibration steps; DiT (s) is measured per-clip denoising time ($\dagger$ three-layer density sample).}
\label{tab:fewstep_memory}
\fontsize{8.2}{9.75}\selectfont
\renewcommand{\arraystretch}{1.03}
\begin{minipage}[t]{0.488\textwidth}
\textbf{(a) 25-step MiniMax-H3} (T2VA VBench-32, FL2VA I2V-32)\par\vspace{2pt}
\setlength{\tabcolsep}{2.9pt}
\begin{tabular}[t]{llrrrrr}
\toprule
\textbf{Task} & \textbf{Method} & \textbf{Keep} & \textbf{DiT (s)} & \textbf{Spd.} & \textbf{PSNR} & \textbf{Mel} \\
\midrule
\textbf{H3 T2VA} & MC [2,10,18] & 22.0 & 517.7 & 1.29$\times$ & 20.99 & 0.431 \\
 & Chipmunk [3,13] & 23.0 & 628.0 & 1.06$\times$ & \textbf{22.30} & \textbf{0.374} \\
 & \cc CubeSA Med & \cc 15.3 & \cc \textbf{422.0} & \cc \textbf{1.58$\times$} & \cc 19.43 & \cc 0.529 \\
 & \cc CubeSA High & \cc 22.8 & \cc 447.3 & \cc 1.49$\times$ & \cc 21.03 & \cc 0.415 \\
\midrule
\textbf{H3 FL2VA} & MC [0,8,16]$^\dagger$ & 22.0 & 587.9 & 1.24$\times$ & 25.41 & 0.436 \\
 & MC [2,10,18] & 22.0 & 610.2 & 1.19$\times$ & 29.69 & 0.255 \\
 & Chipmunk [3,13] & 23.0 & 685.5 & 1.06$\times$ & \textbf{31.21} & \textbf{0.243} \\
 & \cc CubeSA High & \cc 22.4 & \cc \textbf{503.2} & \cc \textbf{1.45$\times$} & \cc 29.34 & \cc 0.311 \\
\bottomrule
\end{tabular}
\end{minipage}
\hfill
\begin{minipage}[t]{0.488\textwidth}
\textbf{(b) Eight-step H3 FL2VA-Turbo} (I2V-32, Confirm-10)\par\vspace{2pt}
\setlength{\tabcolsep}{2.45pt}
\begin{tabular}[t]{llrrrrr}
\toprule
\textbf{Split} & \textbf{Method} & \textbf{Keep} & \textbf{DiT (s)} & \textbf{Spd.} & \textbf{PSNR} & \textbf{Mel} \\
\midrule
\textbf{I2V-32} & MC [0]$^\dagger$ & 22.0 & 186.0 & 1.27$\times$ & 24.16 & 0.433 \\
 & Chipmunk [0] & 22.2 & 238.6 & 0.99$\times$ & 24.29 & 0.443 \\
 & MC [1], $w{=}1$ & 22.0 & 202.1 & 1.17$\times$ & \textbf{29.46} & \textbf{0.273} \\
 & Chipmunk [1], $w{=}1$ & 22.2 & 247.8 & 0.95$\times$ & 29.45 & 0.286 \\
 & \cc CubeSA Med & \cc 14.5 & \cc \textbf{153.8} & \cc \textbf{1.53$\times$} & \cc 25.16 & \cc 0.420 \\
 & \cc CubeSA High & \cc 21.9 & \cc 166.6 & \cc 1.41$\times$ & \cc 26.96 & \cc 0.363 \\
\midrule
\textbf{Conf.-10} & MC [0]$^\dagger$ & 22.0 & 184.8 & --- & 21.81 & 0.519 \\
 & \cc CubeSA High$^\dagger$ & \cc 19.5 & \cc \textbf{162.3} & \cc --- & \cc \textbf{24.26} & \cc \textbf{0.425} \\
\bottomrule
\end{tabular}
\end{minipage}
\end{table*}

%% file: table4_ablations.tex
\begin{table*}[t]
\centering
\caption{MiniMax-H3 ablations (shaded: \CubeSA{}; panels a--b report CUDA-event ms/layer at 90\% sparsity, panels c--d measured DiT s/clip).}
\label{tab:ablations}
\fontsize{8.15}{9.7}\selectfont
\renewcommand{\arraystretch}{1.03}
\begin{minipage}[t]{0.486\textwidth}
\textbf{(a) 3D query-cube volume $M$} (FA3: 574.8\,ms)\par\vspace{2pt}
\setlength{\tabcolsep}{3.6pt}
\begin{tabular}[t]{lrrrrr}
\toprule
\textbf{Query Group} & \textbf{Path} & \textbf{Attn} & \textbf{Spd.} & \textbf{Rec.\%} & \textbf{Rel.\ L2} \\
\midrule
$64{\times}64$ block oracle & --- & --- & --- & 76.0 & 0.1012 \\
Single query ($M{=}1$) & union & 1308.7 & 0.44$\times$ & 93.0 & 0.0232 \\
$2{\times}2{\times}4$ ($M{=}16$) & union & 217.1 & 2.65$\times$ & 89.5 & 0.0394 \\
\rowcolor{oursbg}$4{\times}4{\times}4$ ($M{=}64$) & direct & \textbf{123.5} & \textbf{4.65$\times$} & 87.5 & 0.0490 \\
$8{\times}8{\times}8$ ($M{=}512$) & direct & 127.8 & 4.50$\times$ & 82.5 & 0.0737 \\
\bottomrule
\end{tabular}
\par\vspace{4pt}
\textbf{(b) Token gather vs.\ key blocking} (FA3: 575.3\,ms)\par\vspace{2pt}
\setlength{\tabcolsep}{4.0pt}
\begin{tabular}[t]{lrrrr}
\toprule
\textbf{Kernel / Layer Path} & \textbf{Attn} & \textbf{Spd.} & \textbf{Rec.\%} & \textbf{Prec.\%} \\
\midrule
Sorted $64{\times}64$ block kernel & 82.8 & --- & --- & --- \\
\rowcolor{oursbg}$64{\times}1$ token-gather kernel & \textbf{82.5} & --- & --- & --- \\
\midrule
Static block mean (layer) & \textbf{113.0} & \textbf{5.09$\times$} & 72.4 & 42.9 \\
Online Q/K clustering & 165.9 & 3.47$\times$ & 64.4 & 39.7 \\
\rowcolor{oursbg}CubeSA learned gather & 121.0 & 4.75$\times$ & \textbf{87.5} & \textbf{55.3} \\
\bottomrule
\end{tabular}
\end{minipage}
\hfill
\begin{minipage}[t]{0.492\textwidth}
\textbf{(c) 50-layer T2VA indexer \& distillation} (FA3 DiT: 668.1\,s)\par\vspace{2pt}
\setlength{\tabcolsep}{3.3pt}
\begin{tabular}[t]{lrrrr}
\toprule
\textbf{Indexer Variant (Top-$K$)} & \textbf{Keep} & \textbf{DiT (s)} & \textbf{PSNR} & \textbf{Mel} \\
\midrule
Cube mean (training-free) & 23.1 & 450.3 & 18.79 & 0.676 \\
3D-pool max (training-free) & 23.0 & 487.8 & 19.18 & 0.707 \\
QK-only distillation (no $V$) & 23.1 & \textbf{447.9} & 20.27 & 0.573 \\
QK student + value target & 23.2 & \textbf{447.9} & 20.57 & 0.520 \\
Cube-mean ($B{=}1$) + value & 23.3 & 448.8 & 20.48 & 0.525 \\
\rowcolor{oursbg}3D-AvgPool ($B{=}8$) + value & 23.3 & 448.7 & \textbf{20.71} & \textbf{0.516} \\
\bottomrule
\end{tabular}
\par\vspace{4pt}
\textbf{(d) Eight-step warmup \& support controls} (FA3 DiT: 235.7\,s)\par\vspace{2pt}
\setlength{\tabcolsep}{3.2pt}
\begin{tabular}[t]{lrrrrr}
\toprule
\textbf{Control ($p{=}0.90$)} & \textbf{Keep} & \textbf{DiT (s)} & \textbf{PSNR} & \textbf{LPIPS} & \textbf{Mel} \\
\midrule
No warmup ($w{=}0$)$^\dagger$ & 13.0 & \textbf{143.5} & 20.46 & 0.3163 & 0.655 \\
No local self-cube & 14.1 & 153.3 & 23.41 & 0.2426 & 0.442 \\
Fixed Top-$K$ ($w{=}1$)$^\dagger$ & 12.6 & 151.4 & \textbf{25.29} & 0.1984 & 0.446 \\
\rowcolor{oursbg}Online Top-$p$ + self-cube & 14.5 & 153.8 & 25.16 & \textbf{0.1979} & \textbf{0.420} \\
\bottomrule
\end{tabular}
\end{minipage}
\end{table*}